# SliceHeads: A Python Package for Benchmarking Classification Heads on Frozen 2D Vision Foundation Model Embeddings for Volumetric Medical Imaging

Moshe Amitay[a], Efrat Lifshitz[a], and Talia Yeshua[b]

[a]Department of Bioinformatics, Jerusalem College of Technology, Jerusalem 91160, Israel
[b]Department of Applied Physics, Jerusalem College of Technology, Jerusalem 91160, Israel

**Corresponding author:** Moshe Amitay, Email: mamitay@g.jct.ac.il

## Abstract

Frozen two-dimensional (2D) vision foundation models such as DINO make it practical to represent a three-dimensional (3D) computed tomography (CT) or magnetic resonance imaging (MRI) scan as a variable-length sequence of slice embeddings rather than as a raw voxel volume, avoiding end-to-end training of a fully 3D encoder. However, comparing diverse aggregation strategies under a unified, reproducible pipeline remains challenging. We present SliceHeads, an open-source Python framework for benchmarking heterogeneous classification heads on frozen slice-level embeddings within a common training, optimization, evaluation, and interpretation workflow. The framework includes ten classification heads across six aggregation families, a self-describing Hierarchical Data Format version 5 (HDF5) embedding store, declarative hyperparameter search, and model-agnostic slice-level attribution using leave-one-slice-out ablation. We demonstrate SliceHeads on 1,063 chest CT studies from MosMedData using nested cross-validation for binary classification of COVID-19-related pulmonary involvement. All ten heads were evaluated for classification using both DINOv3 and RAD-DINO embeddings, while slice-level localization was assessed using DINOv3 on 50 radiologist-annotated studies. The highest area under the receiver operating characteristic curve (ROC-AUC) point estimates were obtained by mean pooling with DINOv3 (0.853) and by a hybrid recurrent–convolutional model with RAD-DINO (0.834), while head rankings differed across encoders. Simple pooling remained highly competitive. Classification performance did not reliably predict localization quality, and model-agnostic occlusion yielded higher slice-level localization ROC-AUC than native attention in all three evaluated attention-based heads. SliceHeads therefore provides a reproducible and extensible framework for jointly benchmarking embedding representations, aggregation strategies, and slice-level interpretation in volumetric medical imaging.

**Keywords:** Volumetric medical imaging; Vision foundation models; Slice embeddings; Multiple-instance learning; Benchmarking; Slice-level localization

# 1 Introduction

Three-dimensional (3D) medical imaging modalities such as computed tomography (CT) and magnetic resonance imaging (MRI) are widely used in clinical diagnosis [1,2]. Unlike two-dimensional (2D) images, volumetric scans contain information across ordered slices, where relevant findings may be focal or distributed [3]. Therefore, study-level classification requires models that can aggregate slice-level information while retaining the ability to identify informative regions of the scan [3].

Training fully three-dimensional convolutional or transformer-based models can be computationally expensive and often requires large annotated datasets [3,4]. This is a major limitation in biomedical imaging, where expert annotations are costly and available cohorts are frequently limited in size [4,5]. Recent 3D CT foundation models, including multimodal models such as Merlin [6] and CT-CLIP [7] as well as image-only models such as CT-FM [8], have been pretrained on large CT cohorts and adapted to downstream tasks. Alternatively, 2D vision models such as DINO [9] can be used as feature extractors for individual 2D slices, allowing a 3D scan to be represented as an ordered sequence of slice embeddings rather than as a raw voxel volume. In this approach, the encoder remains frozen and only a downstream aggregation head is trained on the target cohort, decoupling representation learning from the limited downstream dataset. A key advantage of this strategy is that it allows volumetric classification to benefit directly from rapid advances in powerful general-purpose and radiology-specific 2D foundation models, without requiring end-to-end training of a dedicated 3D encoder. Recent encoders such as DINOv3 [10] and RAD-DINO [11] therefore provide increasingly strong slice-level representations that can be evaluated for volumetric tasks.

Recent studies have shown the value of this strategy. Raptor uses frozen 2D foundation models to generate scalable train-free embeddings for 3D medical volumes [12]. The Medical Slice Transformer combines DINOv2 slice features with a transformer architecture for 3D CT and MRI classification and explainability [13]. DinoAtten3D uses DINOv2 slice embeddings with attention-based aggregation for 3D brain MRI anomaly classification [14]. These works demonstrate that 2D foundation models can support volumetric medical image classification; however, systematic comparisons of diverse classification heads using identical frozen slice embeddings remain limited.

Harvey et al. [15] compared pooling and attention-based multiple-instance learning (MIL) methods with 3D CNNs and ViTs across CT and MRI classification tasks, finding mean pooling highly competitive and examining the correspondence between attention weights and pathology locations. Similarly, Tagscherer et al. [16] found that encoder choice had a greater impact than aggregation strategy, focal abnormalities were harder to classify, and no aggregation method significantly outperformed mean pooling.

However, the most suitable aggregation strategy may vary across datasets, depending on the distribution of pathological findings across slices, the quality of slice embeddings, and the size of the cohort. Existing MIL-oriented frameworks such as torchmil [17] and PathBench-MIL [18] provide standardized implementations and benchmarking of multiple MIL models. A reusable and extensible framework is therefore needed to enable researchers to compare heterogeneous aggregation heads through a common interface, while allowing new architectures to be integrated into the same benchmarking pipeline.

Moreover, study-level classification metrics alone cannot determine whether a head correctly identifies slices containing pathological findings, a property that may distinguish aggregation methods even when their classification performance is similar. This motivates the inclusion of a common slice-level attribution procedure and standardized evaluation of localization quality alongside study-level classification performance.

To address these needs, we introduce SliceHeads, an open-source, modular, and extensible framework for study-level classification of 3D medical scans using frozen 2D foundation model embeddings. SliceHeads enables systematic benchmarking of diverse classification heads, including permutation-invariant pooling, attention-based MIL, and order-sensitive architectures, under consistent training, hyperparameter optimization, and evaluation procedures. These architectures capture different assumptions about the distribution of pathological information across slices, from diffuse signals to focal or order-dependent patterns.

As illustrated in Figure 1, each scan is represented by slice embeddings extracted using a frozen encoder and stored in Hierarchical Data Format version 5 (HDF5), decoupling feature extraction from downstream classification. The framework supports integration of new encoders and classification heads and provides model-agnostic slice-level attribution, enabling standardized assessment of localization quality and slice-order sensitivity alongside classification performance, including for architectures without native attention mechanisms.

We demonstrate SliceHeads on the MosMedData CT dataset [19], benchmarking ten heads using both DINOv3 and RAD-DINO embeddings and evaluating scan-level classification, slice-order sensitivity, and slice-level localization on radiologist-annotated scans. A complementary synthetic experiment examines head behavior under controlled focal-signal conditions. Together, these experiments demonstrate the framework's ability to compare aggregation strategies and assess their behavior beyond scan-level classification alone.

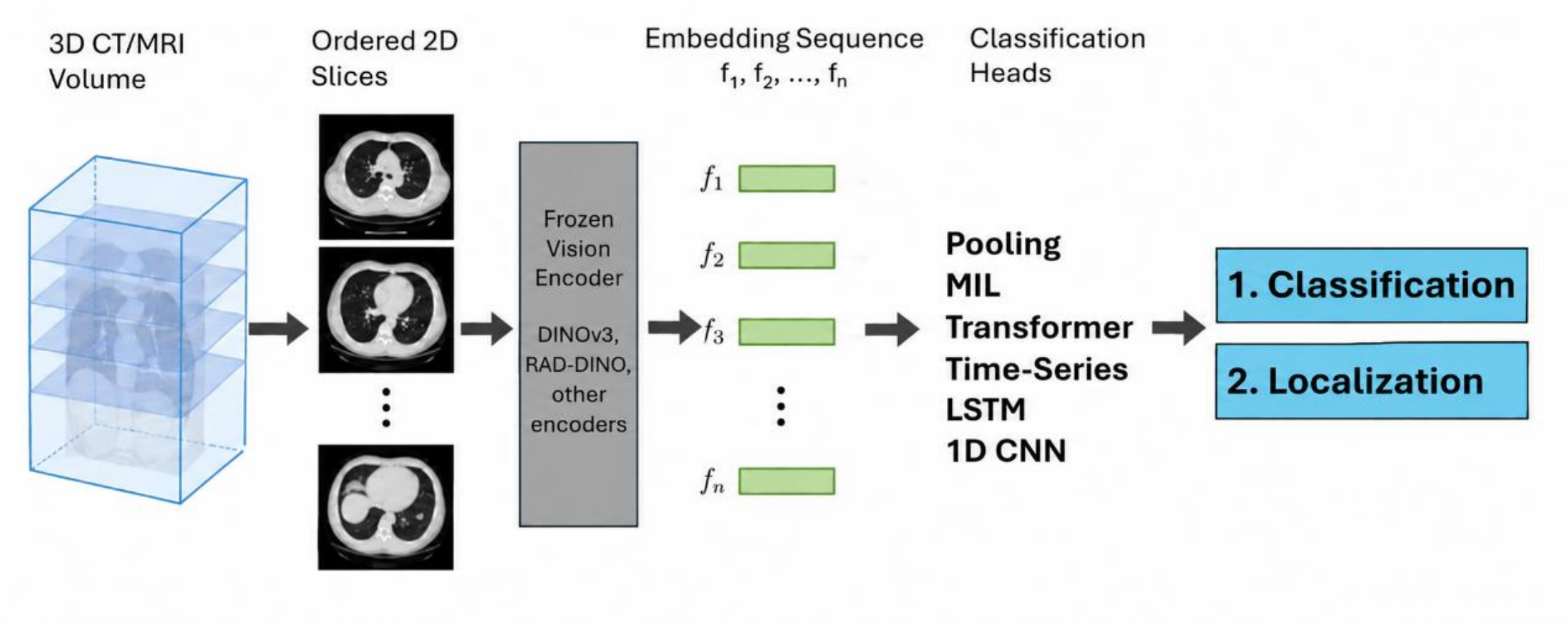

**Figure 1.** Conceptual overview of SliceHeads. A volumetric medical scan is represented as an ordered sequence of frozen 2D slice embeddings, which are processed by interchangeable classification heads to produce study-level predictions and slice-importance scores. Abbreviations: 3D, three-dimensional; 2D, two-dimensional; CT, computed tomography; MRI, magnetic resonance imaging; MIL, multiple-instance learning; LSTM, long short-term memory; CNN, convolutional neural network; 1D, one-dimensional.

## 2 SliceHeads architecture

### 2.1 Framework overview

SliceHeads is a Python package for benchmarking classification-head architectures that aggregate a variable-length sequence of per-slice embeddings into a single study-level prediction for 3D medical scans. An overview of the SliceHeads workflow is shown in Figure 2. The package separates two concerns that are often entangled in ad hoc research code: the image representation, a sequence of frozen 2D-encoder embeddings extracted once per volume and stored in a self-describing HDF5 file (Section 2.3), and the aggregation strategy, one of ten classification heads that consume that representation through a common estimator interface, BaseHead (Section 2.2). Decoupling encoding from aggregation means that the computationally expensive encoding step is performed once per volume, independent of how many heads or hyperparameter configurations are later benchmarked against the result. The ten heads span fixed pooling, attention-based multiple-instance learning, transformer-based aggregation, recurrent-convolutional sequential modeling, convolutional time-series modeling, and ROCKET (RandOm Convolutional KErnel Transform)-based time-series feature extraction. Every head is trained, tuned (Section 2.6), persisted, and explained (Section 2.7) using the same embeddings, data partitions, and evaluation procedures, so that the framework supports classification, hyperparameter optimization, model persistence, and slice-level explanation through one consistent workflow. This standardized pipeline reduces implementation-related variability between heads and improves the comparability of the resulting benchmark. The SliceHeads repository contains the source code, experiment configuration files, and example notebooks required to reproduce and extend the framework. The notebooks cover embedding extraction, benchmarking, nested cross-validation, slice-level localization, and the addition of new classification heads. Together, these resources provide both the implementation used in this study and practical examples for applying SliceHeads to new embedding models and datasets. The code is publicly available at: https://github.com/moamitay/sliceheads. The following subsections describe the head interface, the embedding store, the head catalogue, the handling of variable-length sequences, hyperparameter optimization, and the post-hoc slice-importance procedure used for explanation.

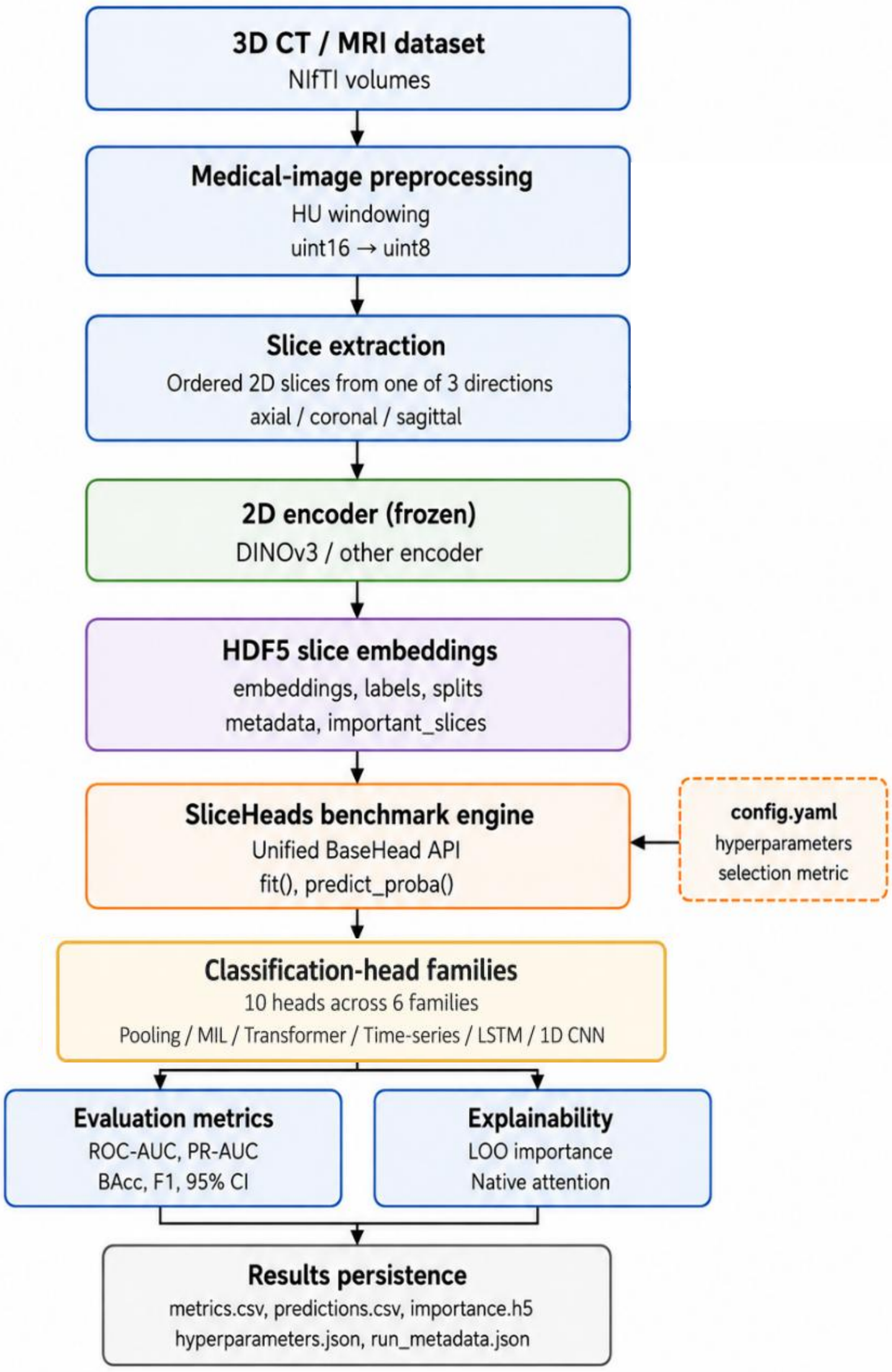

Figure 2: Overview of the SliceHeads framework. The workflow converts 3D CT or MRI volumes into slice-level embeddings using a frozen 2D encoder and stores the embeddings, labels, data splits, and metadata in HDF5 format. Multiple classification-head families are evaluated through a unified benchmarking engine, with hyperparameters and model-selection criteria specified in a config.yaml file. The framework provides standardized performance evaluation and slice-level explainability, while saving predictions, metrics, importance scores, hyperparameters, and run metadata to support reproducibility. Abbreviations: 3D, three-dimensional; 2D, two-dimensional; CT, computed tomography; MRI, magnetic resonance imaging; NIfTI, Neuroimaging Informatics Technology Initiative; HU, Hounsfield units; HDF5, Hierarchical Data Format version 5; API, application programming interface; MIL, multiple-instance learning; LSTM, long short-term memory; CNN, convolutional neural network; 1D, one-dimensional; ROC-AUC, area under the receiver operating characteristic curve; PR-AUC, area under the precision-recall curve; BAcc, balanced accuracy; CI, confidence interval; LOO, leave-one-out.

## 2.2 Unified classification-head interface

To reduce backend-specific differences in data handling and benchmark orchestration, all classification heads implement a common abstract interface, `BaseHead`, following the scikit-learn estimator convention. Each head exposes three public methods: `fit(X, y)`, `predict_proba(X)`, and `predict(X)`.

The input $X$ represents a collection of $B$ scans. Each scan $i$ is represented by a matrix $X_i$ with $N_i$ rows and $D$ columns, where $N_i$ is the number of slices in scan $i$ and $D$ is the dimensionality of each slice embedding. Thus,

$$X = \{X_1, X_2, ..., X_B\}$$

where the matrices may have different numbers of rows because scans contain different numbers of slices. The corresponding label vector $y$ contains $B$ binary labels, with $y_i$ denoting the study-level label for scan $i$. The `predict` method applies a threshold of 0.5 to the positive-class probability returned by `predict_proba`.

Backend-specific operations - including batching, padding, masking, and the underlying training loop - are hidden behind this interface. Consequently, heads implemented using different numerical libraries can be trained, evaluated, saved, optimized, and interpreted through the same benchmark pipeline.

Trained heads are saved in a backend-appropriate format: a serialized scikit-learn estimator, PyTorch model weights, or a fitted aeon transform with its associated linear classifier. Each saved model is accompanied by a manifest recording the head class, constructor parameters, package and schema versions, and input-handling policy (Section 2.5). Recording these parameters explicitly supports reproducible reconstruction of trained models in compatible software environments.

**Extending the head catalogue.** A new aggregation architecture is added by subclassing `BaseHead`, implementing its `fit` and `predict_proba` methods, declaring its variable-length input-handling policy (Section 2.5), and providing a backend-appropriate save/load routine. Once registered in the experiment configuration, the new head uses the same training, evaluation, and interpretation pipeline as the existing heads. A complete worked example is provided in the accompanying example notebooks.

## 2.3 Embedding storage and data validation

To ensure that all heads use identical slice representations and that their provenance is preserved, SliceHeads stores each dataset in a single HDF5 file shared across all heads and hyperparameter configurations. File-level attributes record the encoder identity and version, embedding dimensionality, dataset identity, slice-axis convention, and relevant preprocessing metadata such as intensity-windowing bounds. Each sample stores its embedding matrix, binary label, partition assignment, sample identifier, and, where available, patient and imaging metadata. Optional slice-level annotations can also be stored, with an explicit empty value when no annotation exists, distinguishing the absence of an annotation from incomplete data.

For experiments using predefined data partitions, the file may also store the mean embedding of the training partition for use as the reference in slice-importance estimation (Section 2.7). In cross-validation experiments, this reference is computed separately from the training data of each fold.

Each HDF5 file is validated before use to detect malformed data and potential partition leakage. The validation routine checks for consistent embedding dimensionality across samples, restricts labels to the binary set {0,1} supported by the current release, and verifies that slice-level annotations match the number of slices in the corresponding sample. When patient identifiers are available for all samples, the routine also checks for patient-level leakage across partitions. If patient identifiers are only partially available, the leakage check is skipped for the entire file and a warning is issued.

## 2.4 Classification-head families

Ten classification heads were selected to span complementary assumptions about how clinically relevant information may be distributed across a volumetric scan. Global pooling methods model diffuse or focal evidence without explicitly learning interactions between slices; MIL methods learn which slices are most informative; Transformer-based models capture inter-slice dependencies and positional relationships; recurrent–convolutional models combine sequential context with local convolutional patterns; convolutional time-series models capture local and multiscale patterns along the slice axis; and ROCKET-based methods extract a large set of convolutional time-series features for downstream classification. Together, these six families provide a deliberately heterogeneous benchmark rather than a comparison of closely related variants within a single model class.

The ten heads implemented in SliceHeads rely on different software ecosystems and therefore do not share a common implementation framework. Pooling-based classifiers are naturally expressed as scikit-learn estimators [20], neural-network heads as PyTorch modules [21], and MultiRocket relies on the aeon time-series library [22]. Rather than forcing all heads into a single framework, SliceHeads standardizes only the BaseHead interface (Section 2.2) and allows each head to use the backend best suited to its architecture. The ten implemented heads, together with their aggregation mechanisms, assumed signal structures, and trainable parameter counts, are summarized in Table 1.

Mean pooling and max pooling are standard permutation-invariant aggregation operators for set-structured inputs [23], whereas generalized-mean pooling provides a parameterized interpolation between mean-like and max-like aggregation [24]. The resulting pooled representations are classified using logistic regression. Attention-based multiple-instance learning (ABMIL) and gated ABMIL use learned attention weights to aggregate instances into a bag-level representation [25], whereas dual-stream multiple-instance learning (DSMIL) combines instance-level and bag-level evidence through a dual-stream MIL architecture [26]. TransformerMIL applies a Transformer encoder [27] over the slice sequence, following the broader use of Transformer-based aggregation in multiple-instance learning [28]. InceptionTime [29] and ALSTM-FCN [30] treat the slice sequence as a multivariate time series using a convolutional architecture and a hybrid recurrent–convolutional architecture, respectively. These six neural-network heads are implemented in PyTorch. The tenth head, MultiRocket, extracts fixed-length convolutional features from the slice sequence using the aeon implementation of the MultiRocket transform [31], followed by a logistic regression classifier.

Through the common interface, all heads are evaluated using identical input representations, data partitions, model-selection criteria, and performance metrics within a single declarative experiment configuration (Section 2.6), while retaining their backend-specific training procedures.

**Table 1.** The ten classification heads implemented in SliceHeads, grouped into six methodological families.

| Head | Mechanism | Assumed signal structure | Trainable parameters |
| --- | --- | --- | --- |
| ***1. Global pooling - fixed aggregation, no learned slice weighting*** | | | |
| MeanPool | Averages valid slice embeddings, followed by logistic regression. | Signal is distributed across many slices. | 769 |
| MaxPool | Applies element-wise maximum pooling over valid slice embeddings, followed by logistic regression. | Signal is focal; strong activation in a small number of slices may suffice. | 769 |
| GeMPool | Applies generalized-mean pooling with a tuned exponent p, interpolating between mean-like and max-like aggregation, followed by logistic regression. | The degree of focality is unknown and can be tuned. | 769 |
| ***2. Multiple-instance learning - learned slice weighting*** | | | |
| ABMIL | A tanh multilayer perceptron scores each slice; masked-softmax weights combine slice embeddings by weighted sum. | Only a subset of slices is informative, and their relevance can be learned. | 99,330 |
| Gated-ABMIL | Extends ABMIL with a gated tanh-sigmoid scoring branch. | Slice relevance may require more expressive nonlinear weighting and suppression of irrelevant slices. | 197,762 |
| DSMIL | An instance classifier identifies a critical slice; query-key attention against it forms the bag representation, with instance- and bag-level objectives optimized jointly. | A highly informative slice can anchor the scan-level decision while related slices contribute bag-level evidence. | 198,402 |
| ***3. Transformer - inter-slice self-attention*** | | | |
| TransformerMIL | Multi-layer Transformer encoder over the slice sequence, with sinusoidal positional encoding and a choice of CLS-token, masked-mean, or attention-based pooling. | Slice interactions and slice order may both carry information. | 1,776,897 |
| ***4. Hybrid recurrent-convolutional sequential model*** | | | |
| ALSTM-FCN | Parallel long short-term memory and three-layer 1D convolutional branches are concatenated before classification; the recurrent branch may optionally use attention pooling. | Both sequential context and local convolutional patterns are informative. | 1,263,362 |
| ***5. Convolutional time-series model*** | | | |
| InceptionTime | Parallel multi-kernel 1D convolutions stacked across multiple blocks, followed by global average pooling. | Signal contains local patterns at multiple scales across contiguous slice ranges. | 2,261,889 |
| ***6. ROCKET-based time-series model*** | | | |
| MultiRocket | Applies aeon's MultiRocket kernel transform along the slice axis, followed by logistic regression; over-length scans are windowed and mean-pooled. | Discriminative information is encoded in local and global patterns along the slice axis. | 673 |

**Abbreviations:** MIL, multiple-instance learning; MLP, multilayer perceptron; LSTM, long short-term memory; CNN, convolutional neural network; CLS, classification token; GeM, generalized mean; ABMIL, attention-based multiple-instance learning; DSMIL, dual-stream multiple-instance learning; ROCKET, RandOm Convolutional KErnel Transform; 1D, one-dimensional.

## 2.5 Variable-length sequence handling

At the aggregation stage, each slice is represented by a fixed-dimensional embedding, so the remaining source of variable input size is the number of slices along the through-plane axis. Scans therefore produce embedding sequences of different lengths. Processing multiple scans as a single batch requires these sequences to be padded to a common length. If padded positions were included in pooling, attention, or convolution operations, they could distort the resulting representation. Conversely, resizing or interpolating along the slice axis would break the correspondence between a slice's position in the sequence and its position in the source volume, which is required for slice-importance estimation (Section 2.7).

SliceHeads therefore applies dynamic padding within each mini-batch, using the largest slice count in that batch rather than a fixed dataset-wide maximum. A binary mask identifies positions corresponding to real, non-padded slices. No interpolation or resizing is performed along the slice axis, and slice order and original slice indices are preserved throughout. This allows slice-importance scores to be mapped back to their original positions in the source volume.

Input handling is adapted to the requirements of each head. The pooling and multiple-instance learning heads (MeanPool, MaxPool, GeMPool, ABMIL, gated ABMIL, and DSMIL) receive the padded batch together with the mask and exclude padded positions from pooling or attention computations. TransformerMIL uses the mask as a padding mask within its transformer encoder. ALSTM-FCN uses each sample's true sequence length for its recurrent branch and masked pooling for its convolutional branch. InceptionTime and MultiRocket use dedicated adapters to obtain the fixed-length representations required by their respective backends. For MultiRocket, scans longer than the sequence length established during training are divided into non-overlapping windows, each processed independently, and the resulting feature vectors are averaged so that all slices contribute to the scan representation.

## 2.6 Hyperparameter optimization

The ten heads expose different backend-specific hyperparameters, such as a pooling exponent, attention hidden dimension, transformer depth, or convolutional kernel count. Hyperparameter search spaces are specified declaratively for each head in a YAML configuration file, while a common search protocol and model-selection criterion are used across heads. SliceHeads supports grid search, which evaluates the full Cartesian product of the specified values, and random search, which evaluates a fixed number of sampled configurations.

All heads use the same model-selection metric, area under the receiver operating characteristic curve (ROC-AUC) by default, and the same evaluation procedure. Configurations that fail during training or evaluation are recorded with their errors without interrupting the remaining search. The selected hyperparameters and exact experiment configuration are saved alongside the benchmark results.

Reproducible reruns additionally require the corresponding random seeds and partition or fold assignments to be retained.

When predefined training, validation, and test partitions are used, hyperparameters are selected using the training and validation data only, while the test partition is reserved for final evaluation. The nested cross-validation protocol used for the experiments reported in this manuscript is described in Section 3.1.

## 2.7 Slice-importance estimation

Some heads expose native slice-level signals, such as attention weights or instance scores, whereas others provide no directly comparable measure of slice importance. Direct comparison of model-specific signals would therefore mix differences in localization quality with differences between attribution mechanisms, while leaving some heads without an importance signal at all. SliceHeads consequently applies the same post-hoc procedure to every head, referred to here as *leave-one-slice-out mean-replacement ablation*. The procedure depends only on predicted probabilities and requires neither gradients nor access to a model's internal architecture.

For a scan represented by the ordered embedding sequence $X = (x_1, x_2, \ldots, x_N)$, where $x_k$ is the $D$-dimensional embedding of slice $k$, let $h(X)_{\text{pos}}$ denote the model's predicted probability for the positive class. The baseline probability is $p_0 = h(X)_{\text{pos}}$. Let $\mu_{\text{train}}$ denote the mean slice embedding computed from the corresponding training partition, and let $X^{(k)}$ denote the sequence obtained by replacing only $x_k$ with $\mu_{\text{train}}$. The perturbed probability $p_k$ and signed contribution $\delta_k$ are then defined as:

$$p_0 = h(X)_{\text{pos}}, \quad p_k = h(X^{(k)})_{\text{pos}}, \quad \delta_k = p_0 - p_k. \tag{1}$$

A positive $\delta_k$ indicates that replacing slice $k$ decreases the positive-class probability, whereas a negative value indicates that replacement increases it. A normalized measure of contribution magnitude within a scan is defined as:

$$I_k = \frac{|\delta_k|}{\sum_{j=1}^{N} |\delta_j| + \varepsilon}, \quad \varepsilon = 10^{-9}. \tag{2}$$

The signed contributions $\delta_k$ are retained separately. Normalization is performed within each scan and is intended to support relative ranking of slices; the resulting magnitudes should not be interpreted as directly comparable across different heads or different scans. Mean replacement is used instead of deleting a slice so that the perturbed input has the same sequence length, dimensionality, and positional structure as the original input. Consequently, the baseline and perturbed predictions are obtained from two inputs that differ only in the embedding of slice $k$, allowing their probability difference to be interpreted as the effect of perturbing that slice. Because the procedure depends only on `predict_proba`, it can be applied consistently to all supported heads.

For heads that expose native attention or instance-level signals, these signals are stored alongside the ablation-based scores and evaluated separately where applicable. They are treated as model-specific quantities and are not assumed to be equivalent to the model-agnostic ablation scores.

Generative AI-assisted tools, including Claude Code (Anthropic), were used to support the development of SliceHeads. All AI-assisted code and suggestions were reviewed by the authors, who retain full responsibility for the software implementation and reported results.

# 3 Experimental methods

## 3.1 MosMedData classification protocol

The experiments used a MosMedData-derived cohort of 1,063 chest CT scans from distinct patients [19]. After exclusion of CT-3 and CT-4 studies because of their small sample sizes, the cohort comprised 254 CT-0 scans (23.9%) and 809 CT-1/CT-2 scans (76.1%). CT-1 and CT-2 were combined into the positive class, yielding a binary study-level task of CT-0 versus CT-1/CT-2, corresponding to the absence versus presence of COVID-19-related pulmonary CT findings.

Each volume was decomposed into axial slices. Hounsfield units were clipped to [−1000, 400], linearly rescaled to [0, 255], and converted to 8-bit grayscale. No resampling or interpolation was performed along the slice axis, preserving the original number and order of slices. Encoder-specific two-dimensional preprocessing, including resizing, channel handling, and normalization as required, was applied by the corresponding encoder image processor. Each slice was then encoded independently using frozen DINOv3 ViT-B/16 [10] and RAD-DINO [11] encoders, and the final-layer class token was retained as the slice embedding. Embeddings and metadata were stored once in HDF5 and reused for all downstream head training.

Classification performance was evaluated using five-fold stratified nested cross-validation with a three-fold inner loop for hyperparameter selection. The same outer folds were used for all heads. Within each outer-training fold, hyperparameters were selected according to mean inner-fold ROC-AUC; the selected configuration was then refit on the complete outer-training fold and evaluated once on the corresponding held-out outer-test fold. No outer-test scan was used for model fitting or hyperparameter selection. Balanced class weights were used during training.

The primary performance estimate was pooled out-of-fold ROC-AUC across the five outer folds, with 95% confidence intervals obtained from 2,000 class-stratified bootstrap resamples at the scan level. Additional metrics included area under the precision-recall curve (PR-AUC), balanced accuracy, sensitivity, specificity, and per-class F1 score. Pairwise differences in ROC-AUC between the ten heads were assessed separately within each encoder setting using the same pooled out-of-fold predictions and 5,000 paired, class-stratified bootstrap resamples, with identical resampled scan indices shared across heads. For each pair, the bootstrap distribution of $\Delta \mathrm{AUC}$ was used to derive a 95% confidence interval and a two-sided p-value. The 45 pairwise p-values were adjusted within each encoder setting using the Holm–Bonferroni procedure at $\alpha = 0.05$. Adjusted pairwise results were summarized using a compact-letter display: heads sharing at least one letter were not significantly different after correction, whereas heads sharing no letters were significantly different.

For comparison with a volumetric approach, a 3D DenseNet121 model [32], implemented using MONAI [33], was trained from random initialization and evaluated using the same five outer cross-validation folds. Within each outer-training fold, 15% of the data were reserved for stratified validation. Training consisted of an initial classification-layer optimization stage followed by full-network training, with class-weighted loss, balanced sampling, and data augmentation. CT volumes were clipped to −1000 to 100 HU, rescaled to [0, 1], and resized to 512 × 512 × 40 voxels. The best-performing model from the second training stage was selected based on validation ROC-AUC and evaluated on the held-out outer-test fold.

## 3.2 Slice-order sensitivity

Slice-order dependence was evaluated using the same MosMedData–DINOv3 outer-fold models as in the primary classification analysis, without retraining or retuning. The four order-aware sequence heads, InceptionTime, ALSTM-FCN, MultiRocket, and TransformerMIL, were re-evaluated on their held-out outer-test scans after ten independent random permutations of slice order. Permutation-invariant pooling and MIL heads were included as negative controls.

For each head, pooled out-of-fold ROC-AUC was computed for the original slice order and for the shuffled evaluations. Order sensitivity was quantified as:

(3)

$$\Delta \mathrm{AUC} = \mathrm{AUC}_{\mathrm{ordered}} - \mathrm{mean}(\mathrm{AUC}_{\mathrm{shuffled}})$$

Confidence intervals and p-values were estimated using 5,000 paired, class-stratified bootstrap resamples with shared scan indices across conditions. Evidence of order sensitivity was defined by a 95% confidence interval for $\Delta \mathrm{AUC}$ that excluded zero. The permutation-invariant negative-control heads were additionally verified to remain unchanged after shuffling.

## 3.3 Slice-level localization protocol

Slice-level localization was evaluated on 50 positive MosMedData studies with radiologist-provided binary slice-level annotations (Figure 3). The same frozen DINOv3 embeddings and nested cross-validation splits used for the classification analysis were retained. All heads were trained using study-level labels only. The slice annotations were used exclusively for post-hoc localization evaluation and were never used for model fitting or hyperparameter selection. Each annotated study was evaluated only with the outer-fold model for which that study had been held out from both training and inner-fold hyperparameter selection, yielding fully out-of-fold localization estimates.

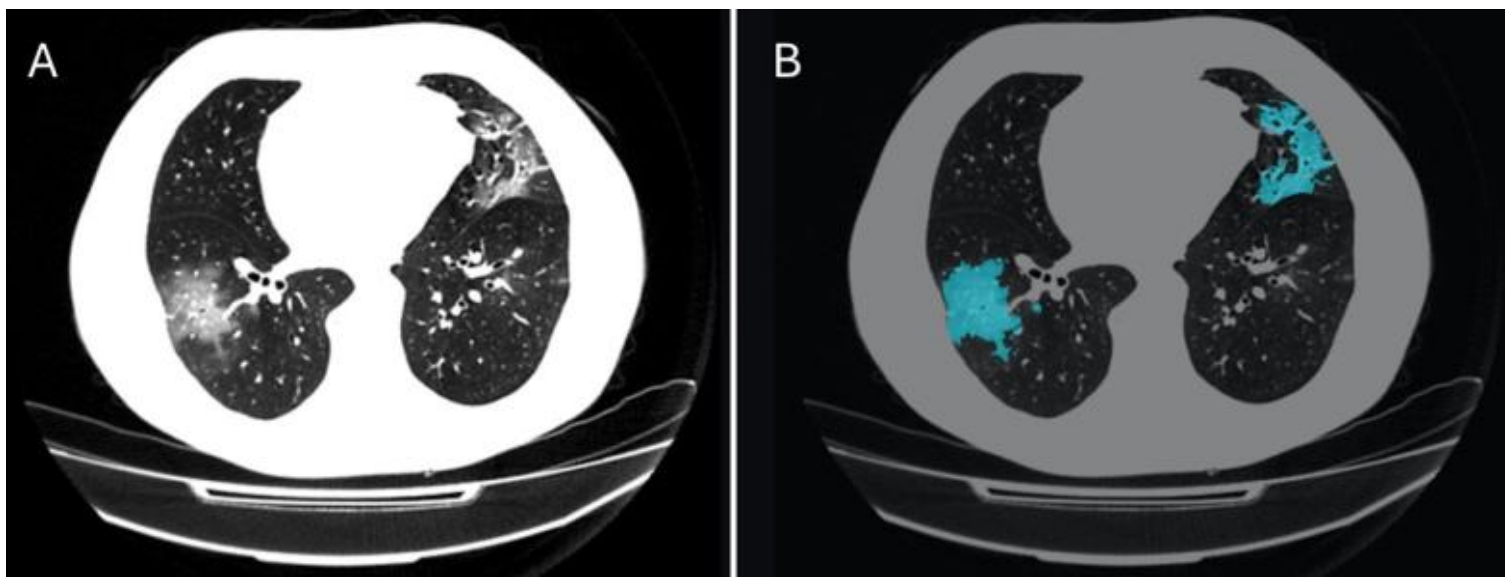

Figure 3: Representative axial CT slice from a positive study (CT-1), with expert-defined masks delineating regions of COVID-19 pulmonary involvement. These lesion annotations provided the slice-level ground truth for the localization analysis of the 50 mask-annotated positive scans.

Slice importance was computed using the model-agnostic mean-replacement procedure described in Section 2.7, with the reference mean calculated from the corresponding outer-training fold. Because all annotated studies belonged to the positive class and the ground-truth annotations marked slices containing positive-class pulmonary involvement, localization was evaluated using only positive contributions, normalized within each scan; these correspond to slices whose replacement reduced the predicted probability of the positive class. Negative contributions were retained by the framework but were not treated as evidence of pathology in this localization analysis. For ABMIL, gated ABMIL, and DSMIL, the available native attention signal was evaluated separately; DSMIL instance scores were also included as an additional model-specific signal.

Localization performance was calculated independently for each study using slice-level ROC-AUC and Precision@$K$, where $K$ was the number of annotated positive slices in that study. Metrics were macro-averaged across the 50 studies, and 95% confidence intervals were obtained from 2,000 study-level bootstrap resamples. All reported localization estimates were therefore fully out-of-fold**.**

### 3.4 Synthetic focal-signal experiment

To examine aggregation-head behavior under controlled focal-signal conditions, we generated synthetic sequences of 768-dimensional slice embeddings, without using CT images. Each dataset contained 1,000 simulated scans (500 positive and 500 negative), with variable slice counts approximating those of MosMedData. In positive scans, a discriminative signal was introduced into a contiguous interval comprising approximately 10% of the slices. Signal strength was varied across five levels ($\alpha = 2, 4, 6, 8, 16$), using five independent random seeds. All ten aggregation heads were evaluated using the same classification and model-selection pipeline. The complete data-generation procedure and experimental parameters are provided in Supplementary Information, Section S1.

## 4 Results

## 4.1 MosMedData Scan-Level Classification Results

Before comparing the aggregation heads, we first characterized how pathology was distributed across axial slices. COVID-19 pulmonary involvement in the annotated cohort was typically present across multiple lung regions and, consequently, across multiple slices, as illustrated in Figure 3. Among the 50 annotated CT-1 studies, the mean fraction of slices containing annotated pathology was $K/N = 0.38$, where K denotes the number of pathology-containing slices and N the total number of slices in the scan (Figure 4). This indicates that, in this cohort, the pathological signal was relatively diffuse rather than highly focal. Table 2 summarizes the classification performance of all ten heads using DINOv3 and RAD-DINO slice embeddings. ROC-AUC was selected as the primary evaluation metric because it quantifies the ability of each classification head to discriminate between the two classes across all possible decision thresholds, without relying on an arbitrarily chosen operating point.

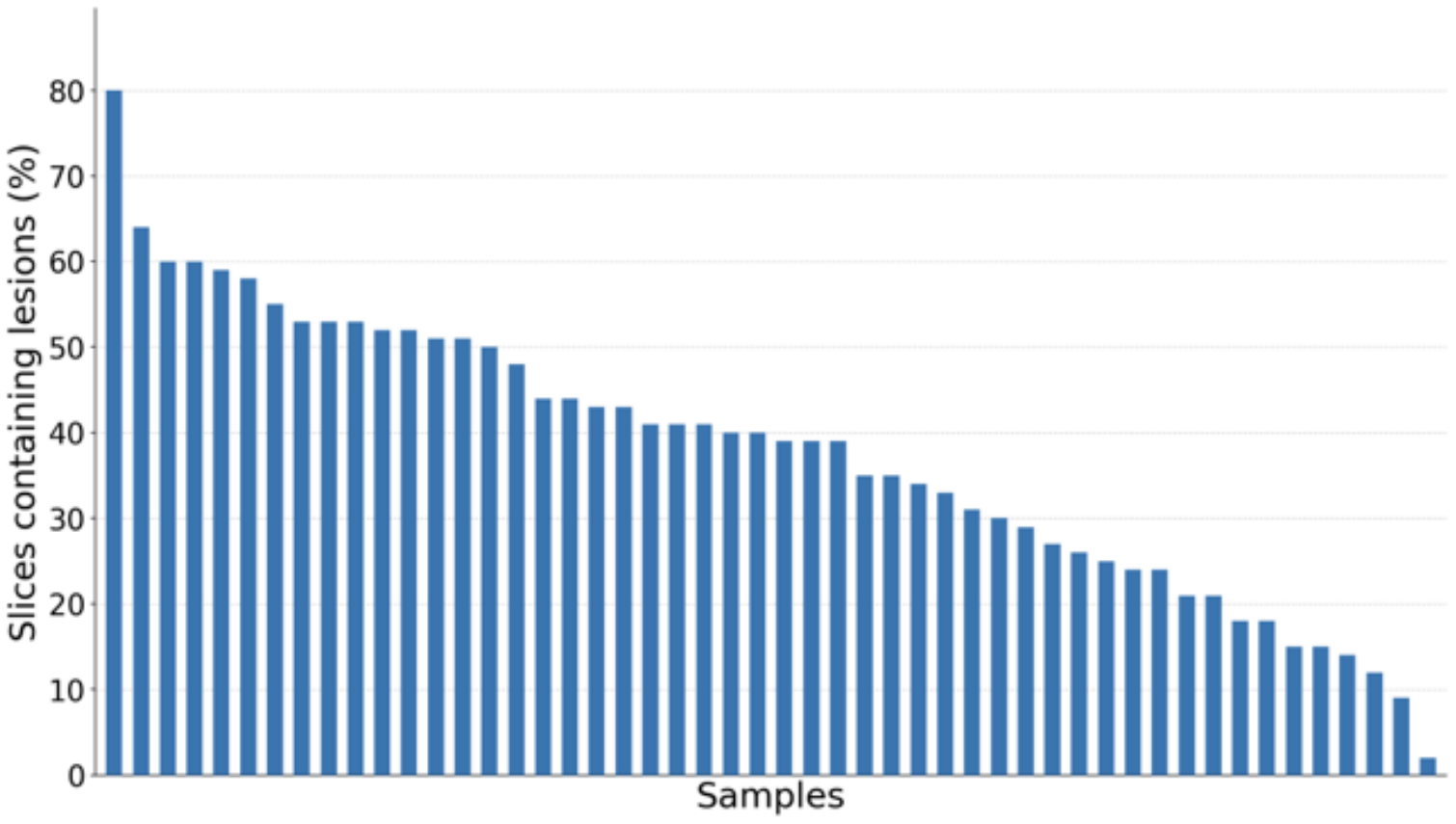

Figure 4. Distribution of lesion burden across the 50 annotated MosMedData studies. Each bar shows the percentage of axial slices containing a lesion annotation in one study (K/N, where K is the number of lesion-bearing slices and N the total number of slices). The mean K/N was 0.38.

Table 2. Nested cross-validation performance of the ten SliceHeads classification heads on the MosMedData-derived cohort (N = 1063) using DINOv3 and RAD-DINO embeddings, together with an end-to-end 3D DenseNet121 baseline for comparison. ROC-AUC denotes pooled out-of-fold performance. Statistical groups are based on Holm-adjusted paired bootstrap comparisons within each encoder setting; heads sharing at least one letter are not significantly different. Δ denotes DINOv3 minus RAD-DINO ROC-AUC. Rows are ordered by DINOv3 ROC-AUC; ordering is descriptive only.

| Head | DINOv3 | | RAD-DINO | | Δ |
|---|---|---|---|---|---|
| | **ROC-AUC** | **Statistical Group** | **ROC-AUC** | **Statistical Group** | |
| MeanPool | 0.853 | A | 0.832 | A | +0.021 |
| InceptionTime | 0.847 | ABC | 0.821 | AB | +0.026 |
| GeMPool | 0.843 | AB | 0.817 | A | +0.026 |
| ALSTM-FCN | 0.825 | BC | 0.834 | A | −0.009 |
| MaxPool | 0.815 | CD | 0.785 | B | +0.030 |
| TransformerMIL | 0.776 | DE | 0.805 | AB | −0.029 |
| Gated-ABMIL | 0.739 | EF | 0.791 | AB | −0.052 |
| ABMIL | 0.721 | FG | 0.801 | AB | −0.079 |
| DSMIL | 0.716 | FG | 0.680 | C | +0.036 |

| Head | DINOv3 | | RAD-DINO | | Δ |
|---|---|---|---|---|---|
| | **ROC-AUC** | **Statistical Group** | **ROC-AUC** | **Statistical Group** | |
| MultiRocket | 0.676 | G | 0.672 | C | +0.004 |
| 3D DenseNet121 | 0.807 | | | | |

With DINOv3 embeddings, MeanPool achieved the highest ROC-AUC point estimate (0.853), followed closely by InceptionTime (0.847) and GeMPool (0.843). These methods belonged to overlapping upper statistical groups, indicating no significant separation among the best-performing heads after Holm correction. With RAD-DINO embeddings, ALSTM-FCN achieved the highest point estimate (0.834), while MeanPool, GeMPool, InceptionTime, TransformerMIL, ABMIL, and Gated-ABMIL also belonged to overlapping upper statistical groups. DSMIL and MultiRocket were among the weakest-performing methods under both embedding representations.

The relative behavior of the heads depended on the embedding representation. Several pooling and sequence-based heads changed only modestly between DINOv3 and RAD-DINO, whereas the attention-based MIL heads were more representation-sensitive. For example, ABMIL improved from 0.721 to 0.801 and Gated-ABMIL from 0.739 to 0.791 with RAD-DINO, whereas DSMIL decreased from 0.716 to 0.680. These results indicate that the performance of an aggregation head cannot be considered independently of the underlying embedding representation.

Despite these shifts, simple pooling remained highly competitive under both embedding representations. MeanPool and GeMPool consistently occupied the upper statistical groups, indicating that greater architectural complexity did not translate into improved classification performance in this cohort. Overall, these findings support joint evaluation of the embedding representation and aggregation head rather than selection of either component in isolation.

For comparison, the 3D DenseNet121 baseline achieved a pooled ROC-AUC of 0.807, lower than the best SliceHeads configurations obtained with DINOv3 (0.853) and RAD-DINO (0.834). Additional classification metrics, including pooled ROC-AUC with 95% confidence intervals, fold-wise ROC-AUC, PR-AUC, and balanced accuracy, are provided in Supplementary Tables S2 and S3.

## 4.2 Sensitivity to axial slice order

To evaluate whether sequence-sensitive heads exploit information encoded in the axial ordering of CT slices, we reused the same five outer-fold models from the nested cross-validation analysis described in Section 4.1. No model was retrained, retuned, or resplit. Instead, the held-out test scans from each outer fold were re-evaluated after random permutation of their slice embeddings. Ten independent permutations were generated for each scan, while all other aspects of the evaluation protocol were kept unchanged. Permutation-invariant heads were included as negative controls.

The results are summarized in Table 3. MultiRocket showed the strongest sensitivity to slice-order permutation, whereas InceptionTime and ALSTM-FCN showed smaller but significant decreases in performance. TransformerMIL showed only a small, non-significant change. The permutation-invariant negative-control heads remained unchanged, as expected.

Overall, these findings indicate that several sequence-based heads exploit order-dependent information in the slice representations. However, the effect was modest for the two strongest sequence models, InceptionTime and ALSTM-FCN, suggesting that most of their discriminative information was retained after axial order was removed.

Table 3. Sensitivity of sequence-based SliceHeads classifiers to random permutation of axial slice order using DINOv3 embeddings. ΔAUC denotes the difference between pooled ROC-AUC in the original order and the mean across ten random permutations. Confidence intervals and p-values were estimated using paired stratified bootstrap resampling. Permutation-invariant heads were unchanged and are not shown.

| Head | ΔAUC [95% CI] | p |
| --- | --- | --- |
| MultiRocket | 0.074 [0.037, 0.110] | $< 0.001$ |
| InceptionTime | 0.025 [0.012, 0.038] | $< 0.001$ |
| ALSTM-FCN | 0.021 [0.012, 0.030] | $< 0.001$ |
| TransformerMIL | 0.005 [−0.003, 0.014] | 0.24 |

## 4.3 MosMedData Slice-Level Localization Results

To evaluate slice-level localization, we compared the per-slice importance signals produced by each head with the radiologist annotations available for the 50 mask-annotated studies. Two attribution sources were evaluated: model-agnostic leave-one-slice-out occlusion, available for all ten heads, and native attention weights, available for the three attention-based MIL heads. All heads were trained using study-level labels only. Slice-level annotations were used exclusively for post-hoc localization evaluation and were not used for model fitting or hyperparameter selection. Any localization capability therefore emerged indirectly from scan-level classification training. Each annotated study was evaluated only by the outer-fold model for which it had been held out from both training and inner-fold hyperparameter selection, yielding fully out-of-fold localization estimates.

Localization performance was quantified independently for each study using slice-level ROC-AUC and precision at K (P@K), where K was defined as the number of annotated pathology-containing slices in that study. The metrics were macro-averaged across the 50 studies, and the results are summarized in Table 4. The two localization metrics were highly concordant across the evaluated signals (Pearson $r = 0.992$). The average chance level for P@K in this cohort was approximately $K/N = 0.38$ (Figure 4), whereas the chance level for ROC-AUC is 0.5.

MeanPool/occlusion achieved the highest localization ROC-AUC (0.748). Gated-ABMIL/occlusion, ABMIL/occlusion, InceptionTime/occlusion, and ALSTM-FCN/occlusion also showed relatively high localization performance.

For all three attention-based MIL heads, occlusion-based importance yielded higher localization ROC-AUC than native attention. Gated-ABMIL achieved 0.731 versus 0.664, ABMIL 0.723 versus 0.592, and DSMIL 0.412 versus 0.372.

Classification and localization rankings differed across heads. MaxPool and TransformerMIL showed relatively strong classification performance but localization close to chance, whereas Gated-ABMIL ranked lower for classification but higher for localization.

DSMIL also showed substantial differences between its slice-level signals. Its instance-classifier scores achieved a localization ROC-AUC of 0.683, while its occlusion-based importance and native attention yielded ROC-AUC values of 0.412 and 0.372, respectively.

Table 4. Out-of-fold slice-level localization performance on 50 radiologist-annotated MosMedData studies. Occlusion rows use model-agnostic leave-one-slice-out perturbation, attention rows use native attention weights, and DSMIL/instance uses DSMIL instance scores. ROC-AUC, area under the receiver operating characteristic curve; P@K, precision at K, where K is the number of annotated positive slices in each study. Bracketed ROC-AUC values indicate 95% bootstrap confidence intervals.

| Signal | ROC-AUC | P@K |
| --- | --- | --- |
| MeanPool/occlusion | 0.748 [0.709, 0.785] | 0.601 |
| Gated-ABMIL/occlusion | 0.731 [0.696, 0.765] | 0.602 |
| ABMIL/occlusion | 0.723 [0.682, 0.761] | 0.567 |
| InceptionTime/occlusion | 0.717 [0.674, 0.760] | 0.589 |
| ALSTM-FCN/occlusion | 0.710 [0.667, 0.751] | 0.567 |
| DSMIL/instance | 0.683 [0.634, 0.728] | 0.540 |
| GeMPool/occlusion | 0.682 [0.647, 0.714] | 0.535 |
| Gated-ABMIL/attention | 0.664 [0.613, 0.708] | 0.520 |
| ABMIL/attention | 0.592 [0.532, 0.648] | 0.459 |
| MaxPool/occlusion | 0.515 [0.488, 0.543] | 0.393 |
| TransformerMIL/occlusion | 0.507 [0.468, 0.547] | 0.361 |
| MultiRocket/occlusion | 0.483 [0.451, 0.518] | 0.331 |
| DSMIL/occlusion | 0.412 [0.379, 0.443] | 0.264 |
| DSMIL/attention | 0.372 [0.324, 0.424] | 0.283 |

## 4.4 Classification on Synthetic Focal-Signal Embeddings

To complement the MosMedData evaluation, we examined the performance of all ten aggregation heads on synthetic embedding sequences containing a discriminative signal restricted to approximately 10% of consecutive slices. Figure 5 shows the mean ROC-AUC as signal strength increased while the fraction of signal-bearing slices remained fixed. At low signal strength ($\alpha = 2$), all heads performed near chance. At $\alpha = 6$, Gated-ABMIL and ABMIL achieved ROC-AUC values of approximately 0.98 and 0.97, respectively, whereas MeanPool remained near 0.58. At $\alpha = 8$, both attention-based heads reached approximately 1.00, while MeanPool achieved 0.64. These results illustrate that aggregation heads can respond differently to a localized discriminative signal, with substantial differences in relative performance under controlled conditions.

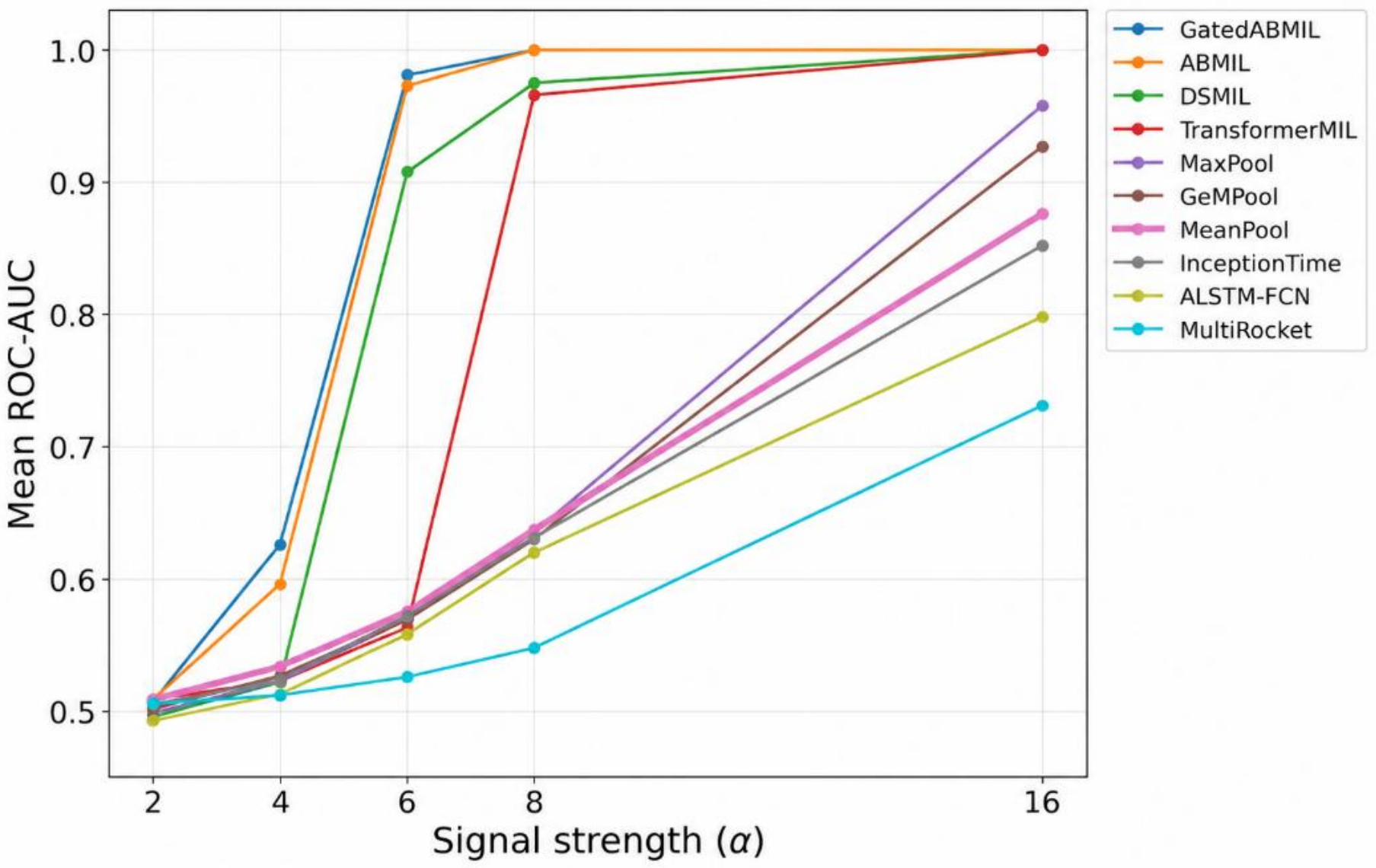

Figure 5. Effect of focal signal strength on aggregation-head classification performance. Mean ROC-AUC of the ten SliceHeads aggregation heads across five signal-strength levels ($\alpha = 2, 4, 6, 8, 16$) using synthetic slice embeddings. The discriminative signal was introduced into a contiguous interval comprising approximately 10% of the slices in positive samples. Results were averaged over five independent random seeds.

# 5 Discussion

SliceHeads makes two main contributions. First, it provides an open and extensible framework for benchmarking heterogeneous aggregation heads on frozen 2D slice embeddings under a common training, optimization, evaluation, and interpretation pipeline. Second, the MosMedData experiments provide an empirical comparison of aggregation strategies and embedding representations for both scan-level classification and slice-level localization, allowing several aspects of head behavior, including encoder dependence, slice-order sensitivity, and localization performance, to be examined within the same experimental setting.

Because the ten heads were evaluated using the same embeddings, data partitions, model-selection criteria, and performance metrics, SliceHeads enables a more controlled comparison of heterogeneous aggregation strategies than separate model-specific pipelines. The encoder-agnostic embedding store also allows different frozen 2D representations to be evaluated without changing the downstream heads, as demonstrated here with DINOv3 and RAD-DINO. In addition, new aggregation architectures can be incorporated through the BaseHead interface and subsequently evaluated using the same hyperparameter-search, evaluation, and slice-importance procedures. Support for scikit-learn, PyTorch, and aeon illustrates that this common interface can accommodate substantially different model families.

This work complements previous studies using frozen 2D representations and specific slice-aggregation strategies for volumetric medical imaging [12–14], systematic evaluations of aggregation strategies and foundation-model representations [15,16], as well as MIL benchmarking frameworks [17,18]. SliceHeads extends these efforts by providing a reusable, cross-family benchmarking framework for ordered slice embeddings, with standardized evaluation of classification performance and model-agnostic slice-level attribution across different aggregation architectures. Beyond identifying the best-performing classifier, benchmarking heterogeneous heads within a shared framework allows different aspects of model behavior to be examined. In MosMedData, mean-like pooling remained highly competitive, while the leading sequence-based models showed relatively modest sensitivity to slice order. At the same time, classification and localization rankings were not consistently aligned, indicating that strong scan-level discrimination does not necessarily imply accurate identification of pathology-containing slices. Together, these findings highlight the value of comparing aggregation strategies not only in terms of classification performance but also in terms of their sensitivity to input structure and their slice-level interpretation. Three findings from the MosMedData demonstration are particularly relevant to these uses and are discussed below.

## 5.1 Mean pooling and the value of comparing aggregation strategies

MeanPool achieved the highest ROC-AUC with DINOv3 embeddings (0.853), with InceptionTime and GeMPool belonging to overlapping upper statistical groups. This finding is consistent with Harvey et al. [15], who found mean pooling highly competitive across CT and MRI datasets and in a semi-synthetic experiment, and Tagscherer et al. [16], who found no significant advantage for more complex aggregation strategies in organ-level CT classification, including for focal abnormalities.

Our complementary synthetic experiment illustrates that substantially different head rankings can emerge under other signal conditions. When discriminative information was introduced into 10% of consecutive slice embeddings, Gated-ABMIL and ABMIL achieved ROC-AUC values of approximately 0.98 and 0.97 at $\alpha = 6$, compared with approximately 0.58 for MeanPool (Figure 5). Together, these findings highlight the value of benchmarking diverse aggregation strategies rather than assuming that one approach will perform best across tasks.

The slice-order experiment revealed another distinction between aggregation heads. MultiRocket showed the greatest sensitivity to slice-order permutation ($\Delta$ROC-AUC = 0.074), despite being among the weakest classifiers overall. In contrast, InceptionTime and ALSTM-FCN achieved substantially better classification performance while showing smaller, although significant, declines following slice permutation. These findings indicate that sensitivity to slice order does not necessarily translate into stronger classification performance. They further demonstrate the importance of evaluating different aggregation architectures empirically, rather than selecting them solely based on their assumed modeling capabilities.

## 5.2 Head choice cannot be separated from the encoder

Replacing DINOv3 with RAD-DINO did not affect all heads equally and changed their relative ranking. Pooling and sequence-based heads showed relatively modest changes, whereas the attention-based MIL heads were substantially more representation-sensitive. ABMIL improved from 0.721 to 0.801 and Gated-ABMIL from 0.739 to 0.791 with RAD-DINO, whereas DSMIL decreased from 0.716 to 0.680. Under RAD-DINO, ALSTM-FCN achieved the highest ROC-AUC point estimate (0.834), while MeanPool remained highly competitive at 0.832. These shifts show that aggregation-head performance depends on the underlying embedding representation, and that head rankings should therefore be reported and interpreted together with the encoder used to generate the slice embeddings.

For comparison, the 3D DenseNet121 baseline achieved a pooled ROC-AUC of 0.807, below the best frozen-embedding configurations obtained with both DINOv3 (0.853) and RAD-DINO (0.834). In this cohort, the frozen 2D embedding approach was therefore competitive, and achieved higher point estimates than end-to-end volumetric training, while avoiding repeated 3D feature learning for each downstream aggregation model.

## 5.3 Classification performance does not guarantee localization quality

Classification and localization performance were not consistently aligned across heads. MaxPool achieved a classification ROC-AUC of 0.815 but localized close to chance (ROC-AUC 0.515), and TransformerMIL showed a similar discrepancy (0.776 versus 0.507). Conversely, Gated-ABMIL ranked lower for classification but among the strongest heads for localization. These findings show that selecting an aggregation head based on scan-level discrimination alone does not ensure meaningful slice-level localization.

Native attention was also not a reliable proxy for pathology localization. For all three attention-based MIL heads, leave-one-slice-out occlusion yielded higher localization ROC-AUC point estimates than the corresponding native attention weights: Gated-ABMIL (0.731 versus 0.664), ABMIL (0.723 versus 0.592), and DSMIL (0.412 versus 0.372). Harvey et al. [15] similarly reported limitations of learned attention in identifying pathology-containing slices. A distinguishing feature of SliceHeads is the use of a common model-agnostic occlusion procedure that enables slice-level attribution across all ten heads, including those without native attention mechanisms.

DSMIL further illustrates this distinction. Its instance-classifier scores localized moderately well (ROC-AUC 0.683), whereas both its occlusion-based importance (0.412) and attention weights (0.372) were below chance. Thus, different importance signals derived from the same fitted model can lead to substantially different interpretations, reinforcing the need to evaluate slice-level explanations against expert annotations whenever available.

### 5.4 Limitations

The primary contribution of this study is the SliceHeads framework, while the experiments demonstrate its benchmarking and interpretation capabilities in specific settings. The clinical evaluation was conducted on a single CT cohort, and additional datasets will be needed to assess how the observed head rankings generalize across different imaging tasks. Although the framework supports different embedding representations, the experimental evaluation included only two encoders, DINOv3 and RAD-DINO, and additional encoders may yield different head rankings. Slice-level localization was evaluated on the 50 studies for which expert annotations were available. Although mean-replacement occlusion provides a common attribution method across architectures, its estimates may be influenced by the choice of replacement embedding and redundancy between neighboring slices. The synthetic experiment provides a complementary controlled demonstration of head behavior under a specific focal-signal condition, rather than establishing performance on clinical focal lesions. Finally, although hyperparameter-search budgets were standardized, architectures with larger search spaces may benefit from more extensive optimization.

## 6. Conclusions

SliceHeads provides an open and extensible framework for benchmarking heterogeneous aggregation heads on frozen 2D foundation-model embeddings for volumetric medical imaging. By standardizing training, hyperparameter optimization, evaluation, and slice-level interpretation within a common workflow, the framework enables reproducible comparison of diverse aggregation strategies and straightforward integration of new heads and embedding models. The MosMedData experiments demonstrated that simple pooling remained highly competitive, head rankings varied across encoders, and strong scan-level classification did not necessarily imply strong slice-level localization. The complementary synthetic experiment further illustrated that substantial differences between aggregation heads can emerge under controlled focal-signal conditions, reinforcing the value of evaluating diverse aggregation strategies within a shared framework.

### CRediT authorship contribution statement

Moshe Amitay: Conceptualization, Methodology, Software, Investigation, Formal analysis, Supervision, Writing – original draft. Efrat Lifshitz: Data curation, Software, Investigation. Talia Yeshua: Methodology, Writing – review & editing.

## Funding

This research did not receive any specific grant from funding agencies in the public, commercial, or not-for-profit sectors.

## Declaration of competing interests

The authors declare that they have no known competing financial interests or personal relationships that could have appeared to influence the work reported in this paper.

## Ethics statement

This study used publicly available, de-identified chest CT scans from the MosMedData dataset and existing radiologist-provided annotations from a public dataset. Institutional ethics approval was not required because the study involved only secondary analysis of existing, de-identified data. No new patient data were collected, and no participants were recruited or contacted.

## Data and Code Availability

The chest CT scans and radiologist-provided lesion annotations used in this study are publicly available through the MosMedData dataset [19]. All source code, experimental configurations, and notebooks required to reproduce the experiments reported in this study are publicly available in the SliceHeads GitHub repository: https://github.com/moamitay/sliceheads.

## Declaration of generative AI and AI-assisted technologies in the manuscript preparation process

During the preparation of this work, the authors used ChatGPT (OpenAI) and Claude (Anthropic) to assist with language editing, improving clarity, and refining the structure and presentation of the text. All AI-assisted content was reviewed and edited by the authors, who take full responsibility for the accuracy, originality, and integrity of the manuscript.